\documentclass[conference]{IEEEtran}
\usepackage[T1]{fontenc}
\usepackage{times}
\usepackage[numbers]{natbib}
\usepackage{graphicx}
\usepackage{eso-pic}
\usepackage{needspace}
\usepackage{placeins}
\usepackage{stfloats}
\usepackage{capt-of}
\usepackage{booktabs}
\usepackage{array}
\usepackage{listings}
\usepackage{amsmath,amssymb}
\usepackage{xcolor}
\usepackage{tikz}
\usetikzlibrary{arrows.meta,positioning}
\usepackage[bookmarks=true,hidelinks]{hyperref}

\definecolor{codebackground}{HTML}{F5F7F8}
\definecolor{titlegreen}{HTML}{4F7D00}
\definecolor{codeborder}{HTML}{D5DFE4}
\definecolor{codeink}{HTML}{243B4A}
\definecolor{codekeyword}{HTML}{326BA3}
\definecolor{codestring}{HTML}{00756F}
\lstdefinestyle{experimentconfig}{
  language=Python,
  basicstyle=\fontfamily{pcr}\fontsize{8.5}{9}\selectfont\color{codeink},
  keywordstyle=\color{codekeyword}\bfseries,
  morekeywords={ExperimentConfig,NodeConfig},
  stringstyle=\color{codestring},
  commentstyle=\color{black!55}\itshape,
  backgroundcolor=\color{codebackground},
  frame=single,rulecolor=\color{codeborder},framerule=.35pt,
  framesep=6pt,xleftmargin=7pt,xrightmargin=7pt,
  columns=fixed,basewidth=.6em,
  keepspaces=true,showstringspaces=false,upquote=true,
  breaklines=false,tabsize=4,numbers=none,
  aboveskip=8pt,belowskip=8pt
}

\newcommand{\sys}{DexScale}
\newcolumntype{L}[1]{>{\raggedright\arraybackslash}p{#1}}
\hypersetup{
  pdftitle={DexScale: A Disaggregated, Live-Editable Framework for Continual Robot Learning at Scale},
  pdfauthor={Sam Mady, Mohak Bhardwaj, Asif Rana, Nicholas Blauch, Jessica Yin, Jayjun Lee, Patrick Yin, Karl Van Wyk, Ankur Handa, Nathan Ratliff},
  pdfsubject={Robot learning systems},
  pdfkeywords={robot learning, System 1 control, live editing, persistent simulation, distributed reinforcement learning, continual learning}
}

\begin{document}
\AddToShipoutPictureFG*{\AtPageUpperLeft{%
  \put(\LenToUnit{\dimexpr1in+\oddsidemargin\relax},\LenToUnit{-0.53in}){\includegraphics[width=1in]{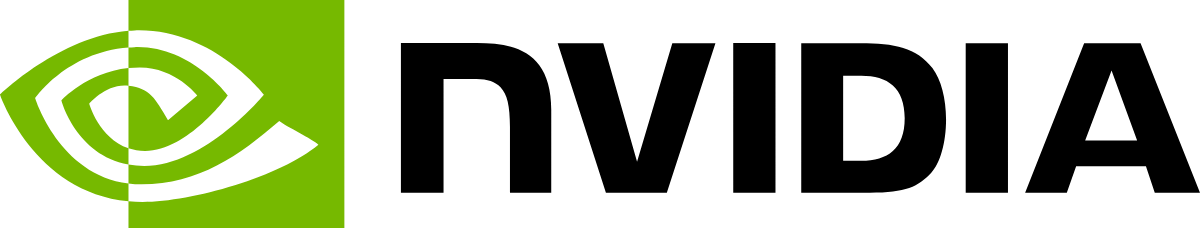}}%
  \put(\LenToUnit{\dimexpr1in+\oddsidemargin\relax},\LenToUnit{-0.62in}){\color{gray}\rule{\textwidth}{0.4pt}}%
}}
\title{\color{titlegreen}\sys{}: A Disaggregated, Live-Editable \\ Framework for Continual Robot Learning at Scale}
\author{\IEEEauthorblockN{Sam Mady, Mohak Bhardwaj, Asif Rana, Nicholas Blauch, Jessica Yin,\\Jayjun Lee, Patrick Yin, Karl Van Wyk, Ankur Handa, Nathan Ratliff}\IEEEauthorblockA{NVIDIA}\thanks{All authors are with NVIDIA. Correspondence: Sam Mady (\href{mailto:smady@nvidia.com}{\texttt{smady@nvidia.com}}).}}
\IEEEoverridecommandlockouts
\IEEEaftertitletext{%
  \vspace{-10pt}%
  \begin{minipage}{\textwidth}
  \centering
  \includegraphics[width=\textwidth]{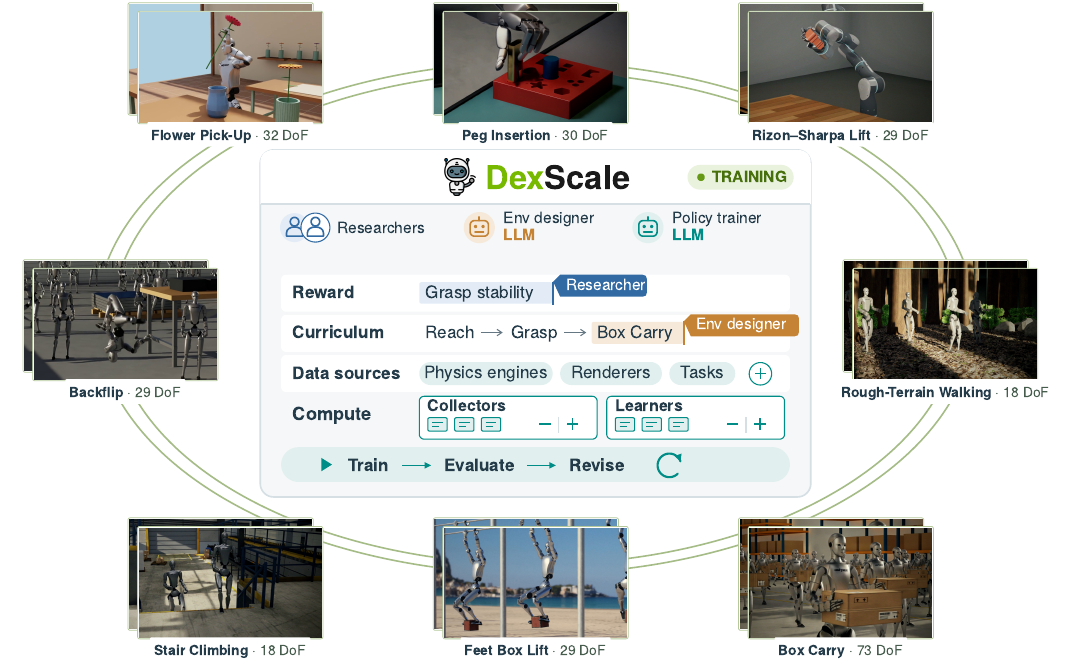}
  \captionof{figure}{\textbf{A shared, live-editable training job.} Researchers and LLM
agents steer one persistent training job, editing its data sources
(physics engines, renderers, tasks), rewards, curricula, and compute
while it runs. Panel labels report policy-controlled joint DoF.}
  \label{fig:campaign}
  \end{minipage}\par
}
\maketitle

\begin{abstract}
Training a single high-frequency motor control policy that captures many
skills with reinforcement learning (RL) increasingly requires many GPUs
working together. Yet today's pipelines run simulation, data storage,
and policy optimization as one tightly coupled job, making training at
this scale both fragile and rigid: a single failed GPU or process brings
down the entire job; every environment must be designed and tuned in
advance; curricula are fixed before training starts; and correcting an
environment error means restarting the entire job from its last checkpoint. We
present \sys{}, a framework that turns RL training from a fixed job into
a persistent, live-editable process directed by researchers and large
language model (LLM) agents. \sys{} splits training into separate
components (simulators that produce training data, a shared GPU buffer
that stores it, and learners that update the policy) so that any of them
can be updated, replaced, or scaled without stopping the job. Each edit
specifies which parts of the running job it preserves and which it
resets. LLM agents monitor the job continuously and revise its tasks,
objectives, data sources, and compute on the fly, turning each observed
behavior into the next experiment without a restart. This enables
\emph{elastic co-training}, in which one policy learns from a changing
mix of tasks and data sources while the compute behind it grows or
shrinks. Training is no
longer static: it becomes an adaptive process, steered by agents, across
thousands of parallel simulated environments. We open-source the
framework at \url{https://dex-scale-framework.github.io/}, alongside
reusable instructions that guide LLM agents in
diagnosing failures, tuning rewards, and warm-starting new training
stages from earlier policies. We hope \sys{} not only enables practical
scaling for continuous-control RL, but also ushers in a new paradigm of
agentic orchestration for long-running autoresearch and continual
learning.
\end{abstract}
\IEEEpeerreviewmaketitle

\section{Introduction}
\label{sec:intro}
Training a robot control policy with reinforcement learning (RL) is an iterative process. A practitioner observes what the policy does, hypothesizes why it fails, and changes the training setup: a reward term, simulator parameters, how widely physical properties are randomized, or the order of training tasks. Each diagnosis requires a fresh training run to test it, so progress depends on how quickly each hypothesis can be tested. Increasingly, this process is orchestrated by large language model (LLM) agents that run this loop around the clock autonomously, e.g., in our experiments, one agent issued over 1,000 training launches
in nine days. At that pace, the bottleneck is 
restarting the job after each change.

While GPU-accelerated simulation has made collecting data fast~\citep{mittal2025isaaclab,zakka2025playground}, most pipelines tightly couple the simulator, data buffer, policy network, and optimizer within a single training job. This coupling creates two bottlenecks: poor GPU resource utilization, and, more critically, a slow iteration cycle. Since simulation and policy learning are interleaved on the same GPU, they compete for memory and wait for each other, leading to poor utilization of the resources. Importantly, this coupling adds significant cost to the iteration cycle---even a small change, such as an edit to the reward code, requires stopping and restarting the entire job. This is wasteful as each restart relaunches the simulator, rebuilds the scene, and reallocates memory before learning can resume, costing minutes of GPU time. Coupling also makes large jobs fragile: when many GPUs train one policy, a single failed process can bring the whole job down.

\begin{figure}[t]
\centering
\includegraphics[width=\columnwidth]{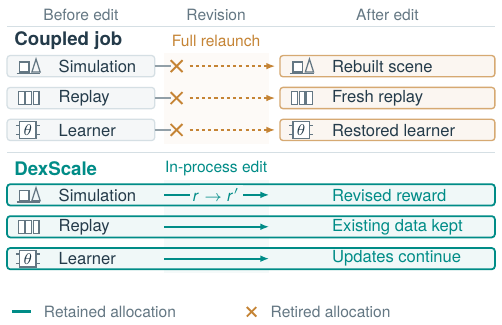}
\caption{\textbf{A reward edit, with and without \sys{}.} Top: a coupled job
stops and relaunches, rebuilding the simulation, the replay buffer, and
the learner. Bottom: \sys{} applies the edit in place; the simulation,
the stored data, and the learner keep running, and new data uses the
revised reward.}
\label{fig:edit-lifecycle}
\end{figure}

\begin{figure*}[t]
\centering
\includegraphics[width=\textwidth]{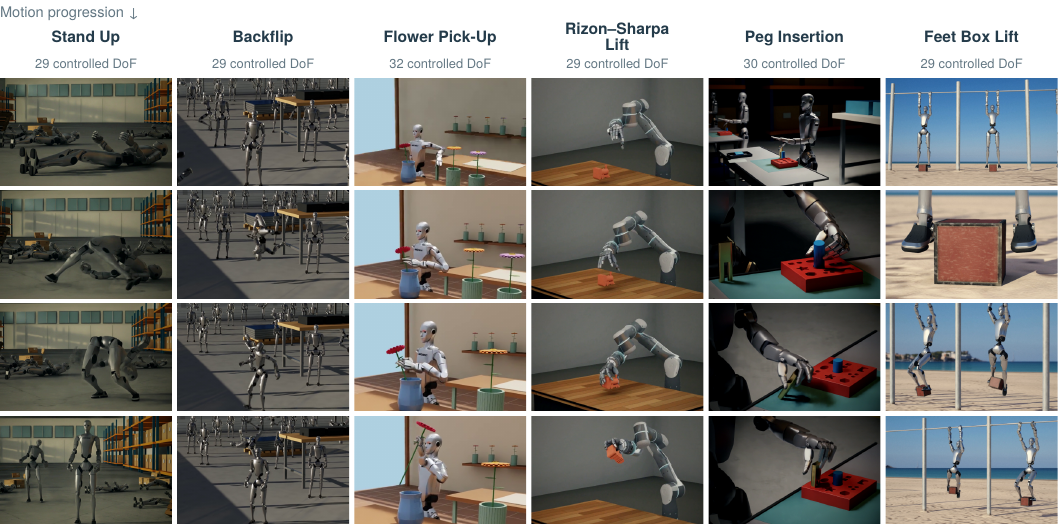}
\caption{\textbf{Trained skills in motion.} Each column progresses from top to bottom.
Columns 1--2 show Stand Up and Backflip policies from the agentic
campaign (Section~\ref{sec:campaign}). Column~3 shows Flower Pick-Up,
obtained by fine-tuning an earlier policy (Section~\ref{sec:operation}). Column~4
shows Rizon--Sharpa Lift, trained with the disaggregated workflow
(Section~\ref{sec:disaggregated}). Columns 5--6 show Peg Insertion with the
FMB assembly board and Feet Box Lift while hanging from a bar.
Counts include joint coordinates controlled by the policy and exclude
explicitly frozen joints; Table~\ref{tab:skill-control} gives the action dimensions
and control mappings.}
\label{fig:skills}
\end{figure*}

Disaggregated RL~\citep{espeholt2018impala,li2023pql,singh2025e2e} removes the first
bottleneck by splitting training into two kinds of processes that run on
different devices: \emph{data generators}, which run the simulator and
collect \emph{trajectories} (sequences of observations, actions, and
rewards), and \emph{learners}, which update the policy from those
trajectories. Because generation and learning no longer wait for each
other, simulation throughput and GPU utilization improve dramatically.
The split alone, however, does not fix the second bottleneck: it does not
say how a running experiment can be changed, or which parts of it survive
the change. \sys{} builds on the split to answer both questions. Because
the simulator runs in its own processes, \sys{} can keep the loaded scene
in GPU memory across edits. When only the task code changes, such as the
reward, the job reuses the loaded simulation instead of rebuilding it,
and the learner keeps training without restarting
(Fig.~\ref{fig:edit-lifecycle}).

Robot learning also increasingly trains one policy on data from several
sources. A policy may learn from two physics engines at once, because
each engine models contact differently and training on both keeps the
policy from overfitting to either one~\citep{lei2025polysim}. It may
learn from images drawn by two different renderers, or mix simulated
rollouts with data collected on a physical
robot~\citep{zang2026rlinfuser}. In most pipelines, each source comes
with its own data format and its own training loop, so combining two
sources means writing custom code to connect them. What is missing is
one common format that any source can write to and any learner can read
from.

A runtime for agent-driven robot learning therefore needs three things:
(i)~a shared data path that accepts many sources and lets generators and
learners join or leave while training continues; (ii)~edits whose effect is
explicit, stating what each one keeps, restores, or resets; and
(iii)~one interface through which researchers and agents make those
edits and build on earlier results.

We present \sys{}, a framework for persistent training jobs that allows researchers and LLM agents to modify running experiments live without stopping and restarting the entire job. This can include changing the reward function, data source, or compute allocation while the rest of the components---the loaded simulator, learner, and stored data---remain intact. 
The next experiment starts in seconds instead of minutes. It also makes
possible what we call \emph{elastic co-training}: training one policy on
several tasks or data sources at once, while the mix of sources and the
GPUs behind each one change during training. Our contributions are:
\begin{itemize}
\item \textbf{Decoupled Infrastructure} Data generators, a shared
GPU experience buffer, and learners run as separate components that can
be replaced or scaled one at a time. Any source that produces the same
data format, such as the PhysX~\citep{nvidiaPhysX} and
Newton~\citep{newton2025} engines, can feed one policy, and each
algorithm sets how its data is sampled, retained, and paced. Because the
processes are separate, a failed data generator restarts while the
learners keep training. A failed learner resumes from its last checkpoint
after a brief pause, without restarting the entire job.
\item \textbf{Explicit Live Edits} Every edit
operation declares what state it keeps, restores, or resets, so
objectives, data generators, and compute can change without rebuilding
compatible simulations.
\item \textbf{Agentic Workflows} A control interface shared by
researchers and LLM agents; a policy library that records each policy
with its configuration and parent checkpoint; and agent skills, written
as Markdown instructions, for reward tuning, curriculum design, and
\emph{multi-stage policy bootstrapping}, i.e., starting each new stage
from an earlier policy.
\item \textbf{Empirical Validation} Policies trained on two physics
engines or two camera renderers at once; elastic co-training of five skills in one job that grew from 8 to 16 GPUs; a
93.4\% reduction in the time from a reward edit to the next training
update; and a nine-day campaign in which a human-guided LLM agent issued
over 1,000 launches to train eight specialist policies.
Figure~\ref{fig:skills} shows policies trained with \sys{}.
\end{itemize}

\section{Related Work}
\label{sec:related}
Three areas of prior work are closest to \sys{}: fast RL training, LLM
agents that revise training, and continual learning. All three meet at the same moment: a researcher, or an agent, has
just watched a policy fail and wants to change something. Fast RL systems make the next training job quick, but it is still a new job. Agent methods write
the change, but typically cannot apply it to a job in progress. Continual learning
measures whether a policy forgets earlier skills as its training
changes, but it studies changes planned in advance, not ones made while
training continues. \sys{} fills the space between them: a
training job that accepts the change while it keeps running.

\subsection{Fast and Distributed RL Training}
\textbf{GPU simulators.}
Over the past few years, simulation has largely stopped being the
bottleneck in robot learning. Isaac Gym, Brax, and MuJoCo Playground run both the physics and the
policy network on the
GPU~\citep{freeman2021brax,makoviychuk2021isaacgym,zakka2025playground},
which lets thousands of simulated robots step in parallel on one device
without copying data back to the CPU. Isaac Lab builds on this foundation
with modular building blocks for tasks, reward functions, and
curricula~\citep{mittal2025isaaclab}. With these tools, a training job is fast once it is set up. Revising its reward or environment, however, still requires stopping the job and launching a new one.

\textbf{Separating data collection from learning.}
Speed within a job also depends on keeping every GPU busy. Distributed
RL does this by placing data collection and policy
updates in separate processes. In the actor--learner design of IMPALA
and Ape-X, many \emph{actor} processes run the environment and collect
experience while a learner process updates the policy from it, so
neither side waits for the
other~\citep{espeholt2018impala,horgan2018apex}. The same split now also
underpins large-scale asynchronous and fault-tolerant RL training for
language models~\citep{sheng2026laminar,chen2025robustrl}. The experience passes
through a \emph{replay buffer}, and Reverb makes the rules for that
buffer configurable~\citep{cassirer2021reverb}: each algorithm decides
which stored samples to train on, when to delete them, and how many
samples to draw for each new one collected. PPO, for example, uses each
batch once and then discards it, whereas SAC samples old data many times.

\textbf{Changing compute during training.}
Because the best split of GPUs between collecting data and updating the
policy shifts as training progresses, DynaRL moves GPUs between data
generation, inference, and training during a job~\citep{wang2026dynarl}.
It pauses the affected workers at a safe point before each change and,
when a training worker moves, transfers its weights and optimizer state
so that no learning progress is lost.

All of these systems change how a training job runs, not what it trains on: its reward, tasks, or environment. Suppose a researcher notices the policy gaming the reward halfway through training and rewrites the reward. Can
the loaded simulator keep running? Is the data already in the buffer
still usable? \sys{} answers both questions for
every change it supports (Section~\ref{sec:editing}).

\subsection{LLM Agents That Revise Training}
\textbf{Writing rewards and curricula.}
Fast simulation shortened each training job, but deciding what to try
next is still time-consuming. LLM agents are increasingly taking over
these decisions, both in machine-learning
research~\citep{lu2024aiscientist,yamada2025aiscientistv2,schmidgall2025agentlab,jiang2025aide,nathani2025mlgym}
and in robot
learning~\citep{hu2026simex,yu2026agenticrobotics,khandelwal2026agentdriven,xiao2026enpire}.
The most common target is the reward: Eureka and Text2Reward write
reward code from a task description, train with it, and revise the code
based on the results~\citep{ma2024eureka,xie2024text2reward}. DrEureka
extends the same loop to \emph{domain randomization}, the ranges over
which physical parameters such as friction and mass are varied during
training~\citep{ma2024dreureka}, and CurricuLLM extends it to
\emph{curricula}, the order in which a policy trains on easier and
harder versions of a task~\citep{ryu2025curricullm}. Other methods
generate the training tasks and environments
themselves~\citep{wang2024gensim,hua2024gensim2,liang2024eurekaverse} or
tune training hyperparameters~\citep{liu2024agenthpo,chowdhury2026lpbrl},
building on automated and population-based
RL~\citep{liaw2018tune,parkerholder2020pb2,parkerholder2022autorl}. A few
recent agents go further and adjust training while a job is in progress~\citep{zhang2025interactivetraining,rao2026trainingmanager}.

\textbf{Looking beyond the reward.}
Success rates can mislead. A policy may reach the goal by exploiting a
flaw in the reward rather than by doing what the designer intended.
RDA addresses this by visually inspecting the policy's behavior and
revising the reward based on what it finds~\citep{lee2026rda}.
RoboSimStudio extends revision beyond the reward to the simulator itself,
letting humans and agents adjust the physics solver, the contact model,
and physical parameters~\citep{chen2026robosimstudio}.

\textbf{Organizing long agent workflows.}
As agents run longer research loops, those loops need structure. HARBOR breaks robot
learning development into stages, such as building the task, designing the
reward, and training the policy~\citep{li2026harbor}. Each stage saves
its code, configuration files, and logs, and must pass checks before the
next one begins, for example confirming that the environment resets and
steps correctly and that a short training job completes. ASPIRE applies
a similar idea to robot programs rather than learned
policies~\citep{lu2026aspire}. It traces a failure to its cause and, once
a fix works, stores the fix as an \emph{agent skill}: a written procedure
the agent can reuse on later tasks. HARBOR and ASPIRE structure an agent's work across separate jobs; \sys{} lets the agent act inside one
running job.

\subsection{Multiple Data Sources and Continual Learning}
\textbf{Training on several sources.}
Different physics engines use different contact models, so a policy
trained in one engine often fails to transfer to another. Training
on several engines at once is a natural remedy~\citep{lei2025polysim}.
In \sys{}, any number of engines can feed the same policy, and they can
be added or removed while training continues (Section~\ref{sec:cotraining}). Physical robots
are another source of experience. USER trains on them asynchronously,
updating the policy while the robot keeps collecting data and storing
past experience so that later training jobs can reuse it~\citep{zang2026rlinfuser}.

\textbf{Keeping earlier skills.}
Every change to a policy's training data carries a risk: the policy may
\emph{forget} skills it already had as it adapts to the new data. Continual learning provides ways to measure this.
Avalanche RL organizes training and evaluation over a sequence of
environments~\citep{lucchesi2022avalancherl}, and LIBERO and Continual
World benchmark how well robot policies transfer knowledge to new tasks
and how much they forget old
ones~\citep{liu2023libero,wolczyk2021continualworld}. These
benchmarks, however, fix the sequence of tasks in advance. \sys{} removes
that assumption: tasks, data sources, and objectives can change in
response to what the policy does, all within one continuing job. This
opens a new continual-learning question, namely whether a single policy
can keep improving as an agent keeps revising its training, and these
benchmarks provide the tools to answer it.

\begin{figure*}[!t]
\centering
\includegraphics[width=0.94\textwidth]{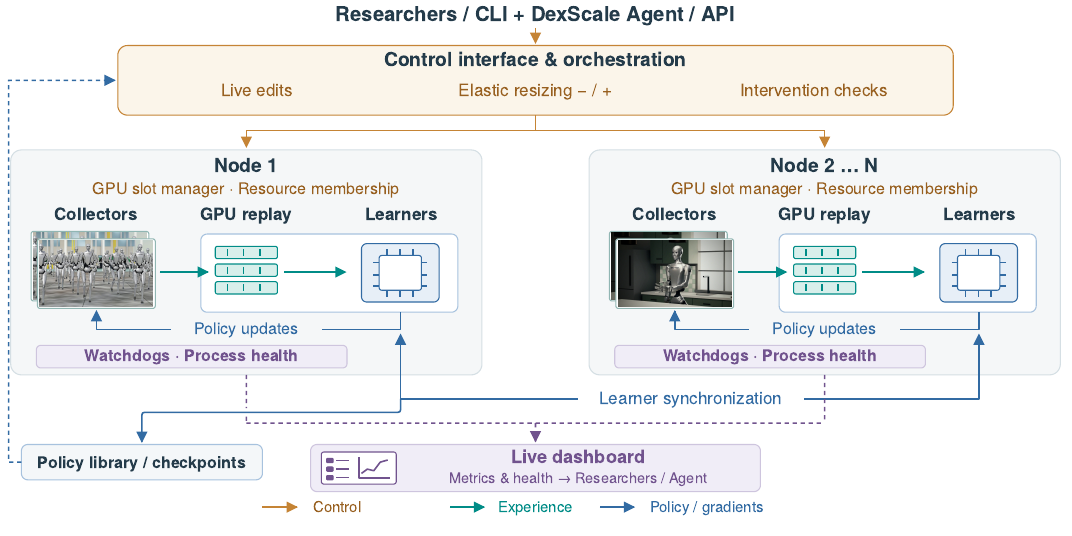}
\caption{\textbf{Distributed runtime.} Researchers and LLM agents send edits
to the control plane, which applies each one within its edit boundary,
resizes the job, and restarts failed workers. On each node, data
generators write trajectories into an experience buffer in GPU memory;
learners train on them, send the updated policy back, and synchronize
gradients across nodes. Trained policies are saved to the policy
library.}
\label{fig:operations}
\end{figure*}

\section{System Architecture}
\label{sec:runtime}
At its core, \sys{} keeps one training job running and lets researchers
and agents edit it on demand. To make that possible, it splits the job into data generators
and learners (Section~\ref{sec:intro}). Each data generator drives thousands of simulated environments in
parallel and records the resulting trajectories. Each learner runs an RL
algorithm, such as PPO or SAC, and uses those trajectories to improve the policy. Generators and learners communicate through a replay buffer in GPU
memory, which we call the \emph{experience buffer}: generators stream trajectories in, learners
pull them out, and after every update the learners push the new policy
back to the generators.

Wrapped around this loop is the \emph{control plane}, the part of \sys{}
that launches these processes, places them on GPUs, and reshapes them
while training continues. Researchers and LLM agents drive it through the
same command-line tool and API. Figure~\ref{fig:operations} shows the
whole system.

\subsection{Data and Policy Exchange}
\label{sec:data-generators}
\textbf{A unified format across sources.}
Generators and learners speak a shared language: a list of named tensors
that the learning algorithm declares up front, each with a shape and a
data type. For PPO, the list holds an observation vector, an action
vector, and a reward for every step, plus the log-probability of each
action. In code, each entry is a \texttt{TensorSpec}. When a generator
connects to a learner, the two share this list, and the experience
buffer lays itself out to match.

This shared format is what makes data sources interchangeable. Any
process that fills these tensors can act as a data generator. A PhysX
generator and a Newton generator fill the same tensors, so both can feed
the same learner, and the learner never needs to know which engine
produced a step. The one requirement is that the data means the same
thing everywhere: every source must use the same coordinate frames,
units, and action conventions. In practice, bringing a new simulator into
a training job means writing one generator, not building a new
pipeline.

\textbf{Zero-copy transfer.}
Generators write trajectories straight into an experience buffer that
lives in the GPU memory of a learner on the same \emph{node}, that is,
the same physical machine, and the learner
reads them in place. A trajectory never takes a detour through CPU
memory, and it never leaves the node that produced it. When a job
spans several nodes, each node runs its own generators, buffer, and
learners. Only gradients cross the network: the learners on all nodes
combine them at every update and train one shared policy. The GPUs spend
their time simulating and learning, not shuffling data.

\textbf{Sending the policy back.}
Each generator acts with its own copy of the policy weights and of the
statistics used to normalize observations. After every update, the learner publishes a fresh copy, so generators
keep collecting while the learner updates and neither side waits for the
other. The trade-off is
that some trajectories come from a policy that is a few updates old. The
learning algorithm decides whether and how to use them, through the
buffer rules described next.

\subsection{Managing Experience in the Buffer}
\label{sec:experience-management}
\textbf{Slots, publishing, and leases.}
The experience buffer is a fixed pool of \emph{slots}, each holding a
fixed number of consecutive steps from one simulated environment. Every
slot follows the same life cycle. A generator claims an empty slot and
fills it as the simulation advances. Once the slot is full, the generator
\emph{publishes} it, and learners can see it. To read it, a learner first
takes a \emph{lease}, which stops any generator from overwriting the slot
until the read finishes. No learner ever reads half-written data.

\textbf{Three rules for using data.}
Publishing makes data available. Three rules, chosen by each algorithm,
decide what happens to it next:
\begin{enumerate}
\item \textbf{Sampling---what to learn from:} which published slots, or
which windows of steps within them, the learner reads next, for example
uniformly, by priority, or newest first.
\item \textbf{Retention---how long data stays:} whether a slot is freed
after one use, kept for a few more uses, or kept until the buffer fills
and it is evicted.
\item \textbf{Flow control---when collection and learning advance:} how
much new data must arrive before \emph{each} update (PPO, for example,
waits for a full fresh batch); a one-time warm-up, that is, how much data
must be collected before the \emph{first} update; and the ratio of data
collected to data consumed.
\end{enumerate}

\textbf{One buffer for many algorithms.}
These three rules turn a single buffer into the backbone for very
different algorithms. Standard PPO grabs a batch of fresh trajectories,
runs its optimization epochs, and frees the batch. A PPO variant that
reuses data keeps each batch for a few more updates, as long as the
policy that collected it is recent enough. SAC and TD3 hold data much
longer and revisit it many times, with flow control setting how many
gradient updates happen per collected step. Prioritized replay swaps in a
different sampling rule and changes nothing else. The algorithm brings
its tensor list, its three rules, and its update step; \sys{} brings the
buffer and the machinery for claiming, publishing, and leasing slots.
Switching from PPO to SAC is therefore a change of rules, not a rewrite
of the data pipeline.

\textbf{Mixing several sources.}
Equal numbers of generators do not guarantee equal amounts of data. One
simulator may run faster than another, and replay may revisit one
source's data more often. When several sources train one policy,
sampling and flow control should be set with the intended mixture in
mind.

\subsection{Keeping the Simulator Loaded}
\label{sec:persistent-simulation}
Starting a simulator is surprisingly expensive. Take the Kuka--Allegro
task used in our experiments, in which a Kuka arm with a 16-joint Allegro hand grasps objects of different shapes and carries them to a target. Before the
first training step, the simulator must launch, load the arm, the hand, and different object meshes into thousands of parallel environments, and allocate their
physics state on the GPU. In our measurements, this setup alone takes
138\,s in PhysX and 22\,s in Newton (Table~\ref{tab:turnaround}). A conventional pipeline incurs the full startup cost---loading assets,
building the scene, warming up the simulation---on every restart, even
when only one line of reward code has changed.

\sys{} incurs the cost once. Simulation runs as an always-on service: a server on
each node manages a pool of GPU worker processes, and each worker
keeps its simulator running whether or not a training script is using
it. Researchers and agents submit training scripts to these workers.
When a script finishes successfully, the worker keeps the physics state
and scene geometry in GPU memory, ready for the next submission.

Each new submission states whether it wants to reuse what is loaded. If
it builds the same scene with the same physics settings, as when only the
reward has changed, setup drops from 138\,s to 3.8\,s for PhysX and from
22\,s to 1.4\,s for Newton. If the scene differs, for example in the
robot, the number of environments, or the physics engine, the worker
builds a fresh one. Either way, each submission brings its own task
logic, such as rewards, observations, and resets, and its own training
components. Only the expensive part is shared. For an agent that
launches more than a hundred revisions a day, as in our campaign
(Section~\ref{sec:campaign}), these savings add up to hours of GPU time
every day.

\subsection{Editing a Running Job}
\label{sec:editing}
Through the control plane, a researcher or an LLM agent can rewrite a
job's reward, add or remove data generators, and grow or shrink the pool
of learners, all while the job runs. This is what turns a training job
from a one-shot launch into something researchers and agents can steer.
The hard question is what survives
each change. In \sys{}, every edit comes with an
\emph{edit boundary} that states which components the edit touches, the
moment it takes effect, and which state is kept, restored from a
checkpoint, or reset. Table~\ref{tab:contract} in
Appendix~\ref{app:contract} lists the boundary of every edit. The most
important cases follow.

\textbf{Editing the reward in place.}
The generators switch to the new reward code, and every step collected
from then on uses it. Nothing else stops: the simulation keeps running,
the learners keep training, and the data already in the buffer stays put
(Fig.~\ref{fig:edit-lifecycle}). Stored data keeps its old reward; it is
not relabeled.

\textbf{Adding or removing a data generator.}
A new generator that fills the same tensors can join a running job and
start writing into the buffer immediately, and an existing generator can
be retired. The other generators and the learners carry on unaffected.

\textbf{Adding or removing a learner.}
The pool of GPUs that update the policy can grow or shrink with the
workload. Learners that stay keep their buffers and their training state.
A newcomer copies the current policy and optimizer state from an existing
learner. The switch happens between two updates, so every learner moves
to the new group at the same moment.

\textbf{Restarting learners from a checkpoint.}
Some revisions need a fresh training process, for example when the task
code is reloaded as a new script. The new learner loads the policy
weights, optimizer state, and normalization statistics from a checkpoint
and starts with an empty buffer. Because the simulators stay loaded
(Section~\ref{sec:persistent-simulation}), even this is far cheaper than
restarting the whole job. A job can therefore pick up from where it is
now or from any checkpoint it has recorded.

\textbf{Recovering from failures.}\label{sec:resilience}
A crashed data generator does not stop training. The remaining generators
keep filling the buffer, the learners keep training, and the control
plane restarts the failed generator, which picks up the current policy
and rejoins the same job. A failed learner costs only a brief pause: the
control plane starts a replacement, which restores the latest checkpoint,
and all learners resume together. Appendix~\ref{app:contract} gives the
details.

\subsection{Configuring a Training Job}
\label{sec:specification}

\begin{figure}[!htbp]
\begin{lstlisting}[style=experimentconfig,aboveskip=2pt,belowskip=2pt]
config = ExperimentConfig(
    name="cross_engine_multitask",
    tasks=["grasp_newton", "reach_physx",
           "reach_newton"],
    task_args={"algorithm": "ppo"},
    per_node=NodeConfig(
        rollout_gpus=["cuda:0", "cuda:1",
                      "cuda:2"],
        learner_gpus=["cuda:2", "cuda:3"],
        envs_per_rollout=4096,
        learner_batch_slots=4096,
        replay_buffer=dict(
            capacity_slots=24576,
            learner_read="zero_copy"),
        learner_inference_policy="frozen",
        rollout_stage="reuse",
    ),
)
\end{lstlisting}
\caption{\textbf{Configuring a training job.} One policy trained on a grasping
task in Newton and a reaching task in both PhysX and Newton, using three
generator GPUs and two learner GPUs.}
\label{fig:config}
\end{figure}

A whole training job fits in one Python configuration object, and
moving from one GPU to a cluster, or from PPO to SAC, means editing this
object rather than writing a new training script. It names
the tasks, the algorithm and policy settings, the buffer rules of
Section~\ref{sec:experience-management}, and which GPUs run generators
and which run learners. The configuration in Fig.~\ref{fig:config} trains a single policy
across two physics engines: a grasping task in Newton and a reaching task in
both PhysX and Newton. Each task name refers to a registered environment,
and all three share the same observation and action format, so one
policy can act in all of them.

Line by line, it sets up the following. Three GPUs run data
generators, one task each, with 4,096 simulated environments per
generator. Two GPUs run learners that train the shared policy, so GPU~2
does double duty as a generator and a learner. Each learner reads 4,096
slots per batch from a 24,576-slot buffer. \texttt{zero\_copy} tells the
learner to read slots in place under a lease rather than copying them
out. \texttt{frozen} tells generators to act with a published copy of the
policy (Section~\ref{sec:data-generators}). And
\texttt{rollout\_stage="reuse"} tells workers to reuse a loaded
simulation whenever it is compatible
(Section~\ref{sec:persistent-simulation}). The policy network and the RL
update come from our learning library, DexRL;
Appendix~\ref{app:dexrl} describes how it plugs into \sys{}.

\textbf{Submitting jobs and saving policies.}
Researchers and LLM agents use the same command-line tool and API to
submit a configuration, watch its progress, and apply the edits of
Section~\ref{sec:editing}. Promising policies go into the policy library
introduced in Section~\ref{sec:intro}. Each entry is a named checkpoint
stored with the configuration that produced it, a snapshot of its
metrics, the code version, and, if it started from another entry, a link
to that parent. A later job can therefore start from any saved policy and
know exactly how it was trained.

\section{Agentic Workflows}
\label{sec:implementation}
\begin{figure*}[t]
\centering
\includegraphics[width=0.96\textwidth]{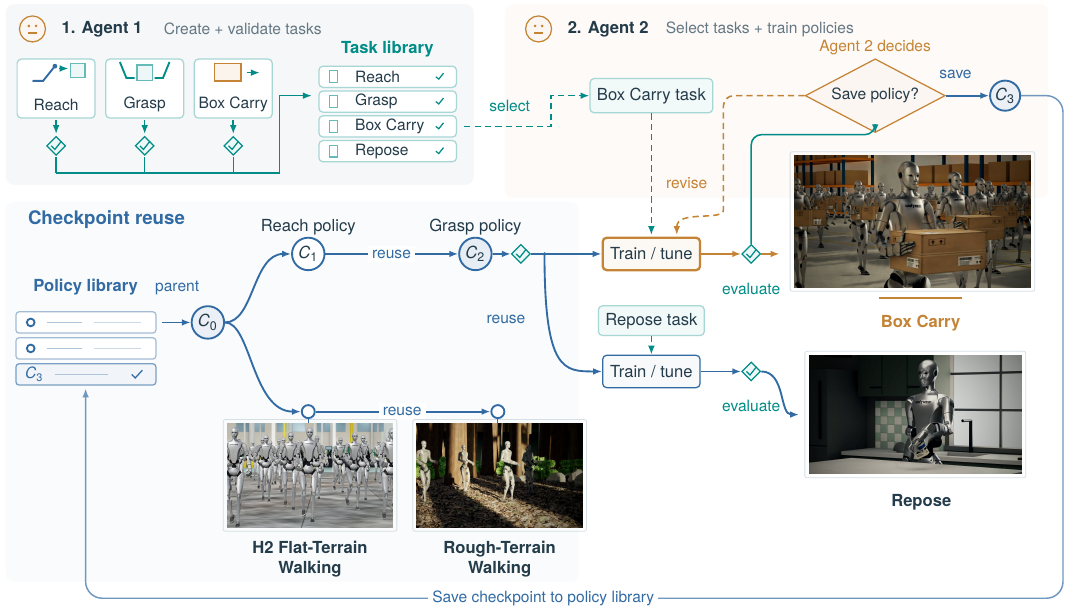}
\caption{\textbf{Task creation and policy discovery (illustrative).} Agent~1
creates and validates tasks for the task library. Agent~2 picks a task
and a starting checkpoint from the policy library, trains and evaluates a
policy, then revises the trial or saves the new checkpoint ($C_3$). Box Carry
and Repose both start from the Grasp policy; a second branch goes from
H2 Flat-Terrain Walking to Rough-Terrain Walking. Snapshots show separately trained policies
(Fig.~\ref{fig:campaign}).}
\label{fig:policy-discovery}
\end{figure*}
A live training job changes how policies are developed day to day. Two
practices matter most: building skills in stages from earlier policies,
and packaging research workflows as agent skills that an LLM agent can
follow.

\subsection{Multi-Stage Policy Bootstrapping}
\label{sec:operation}
Hard skills are rarely learned in one go; they are built in stages, each
starting from the policy learned in the stage before.
Section~\ref{sec:campaign} shows a stair-climbing skill built this way.

The policy library makes this routine. A policy that passes evaluation
is saved, and any later stage can start from it, inheriting its weights
and, where they still fit, its critic and observation-normalization
statistics. Because every library entry records its parent, training can
branch freely: a promising line can continue, a failed revision can go
back to an earlier policy, and several trials can start from the same
checkpoint to try different objectives. Figure~\ref{fig:policy-discovery}
shows two agents working this way, one creating tasks and the other
training policies for them, and the third column of Fig.~\ref{fig:skills}
shows a humanoid Flower Pick-Up policy obtained by fine-tuning an
earlier one. Stages need not be separate jobs, either:
Section~\ref{sec:elastic-evaluation} trains five skills in sequence
inside one running job, moving GPUs to each new skill as it is added.

\subsection{Reusable Agent Skills}
\label{sec:skills}
An agent skill is a written recipe for a research workflow. It tells the
agent what to look at, how to decide on a revision, and when to advance
a curriculum or save a policy. The agent carries out each step through
the control plane, using the same operations a researcher would. We
release three skills:
\begin{itemize}
\item \texttt{dex-agent} watches training, diagnoses failures, and keeps
track of revisions and policy-library entries.
\item \texttt{reward-tuning} relates each term of a shaped reward to the
task-success metric. Because the reward itself changes with every edit,
only a fixed success metric shows whether an edit helped.
\item \texttt{dex-curriculum} builds curriculum stages, starts each one
from a parent checkpoint, and advances only once the success criterion
has held for a sustained period. If a stage fails, it adjusts the stage
and retries from the last successful checkpoint.
\end{itemize}

\textbf{Population-based training.}\label{sec:pbt-skill}
A fourth skill runs population-based training (PBT), which trains
several configurations side by
side~\citep{jaderberg2017pbt,petrenko2023dexpbt}. Every so often it
evaluates them, replaces the weaker ones with copies of the stronger
ones' checkpoints, and perturbs the copies' hyperparameters. \sys{}
applies each of these changes as a live edit, so the population evolves
without restarting the job.

\section{Experimental Evaluation}
\label{sec:evidence}
We evaluate \sys{} in five experiments, each targeting one capability.
A reward edit takes effect in under half a minute, 93.4\% faster than
relaunching the job on a cluster (Section~\ref{sec:latency}). Separating
data generation from learning can train a policy up to $2.97\times$
faster, using a third of the GPU-hours (Section~\ref{sec:disaggregated}).
One policy learns five manipulation skills within a single job that runs
for 77.9 hours without a restart, while skills are added and a second
node joins (Section~\ref{sec:elastic-evaluation}). Co-training on two
physics engines, or two renderers, yields a policy that works on both,
whereas a policy trained on only one often fails on the other
(Section~\ref{sec:cotraining}). Finally, an LLM agent working with
researchers uses \sys{} to train a Unitree H2 humanoid on eight tasks,
from backflips to stair climbing, catching and fixing failures along the
way (Section~\ref{sec:campaign}). Figure~\ref{fig:skills} shows a
selection of the trained policies.

\subsection{Reward Revision}
\label{sec:latency}
\textbf{Setup.}
Changing a reward does not change the simulated scene, yet a standalone
training script rebuilds the scene anyway: every relaunch starts the
simulator and constructs thousands of environments again before
training resumes. \sys{} instead loads the new reward code into the
simulation that is already running
(Section~\ref{sec:persistent-simulation}). We compare the two paths on Kuka--Allegro, on a single node with
4,096 environments and on a four-GPU cluster deployment
with 16,384 environments. We measure the time from submitting the revised reward to the first
logged training update; on the cluster, we do not count the time spent waiting for nodes to be
assigned and started up, since it does not depend on how the edit is
applied.

\textbf{Result.}
Keeping the simulation loaded cuts this time from 160\,s to 24\,s on a
single node, an 85.0\% reduction, and from 423\,s to 28\,s on the
cluster, a 93.4\% reduction. A reward edit thus takes effect in under
half a minute at both scales, while a full restart takes minutes and
grows with the size of the job. Table~\ref{tab:turnaround} in
Appendix~\ref{app:execution} also reports intermediate options, such as
restarting only the pool of simulation workers.

\subsection{Disaggregated Training Efficiency}
\label{sec:disaggregated}
\textbf{Setup.}
Next, we ask whether separating data generation from learning also
speeds up training itself. We train Kuka--Allegro with PPO on four L40S
GPUs. Training uses \emph{automatic domain randomization} (ADR), a
curriculum that widens the range of training conditions as the policy
improves. In this task, ADR levels~0 to~50 vary the initial object and
robot states, observation noise, disturbances, and physical parameters,
and level~50 is the hardest. We measure the wall-clock time to reach
it. In the synchronous baseline, every GPU alternates between collecting trajectories and updating the
policy, so while it updates the policy, its simulation sits idle, and
vice versa. In the \sys{} configuration, three GPUs only generate data
and one GPU only learns.

\begin{figure}[!htbp]
\centering
\includegraphics[width=\columnwidth]{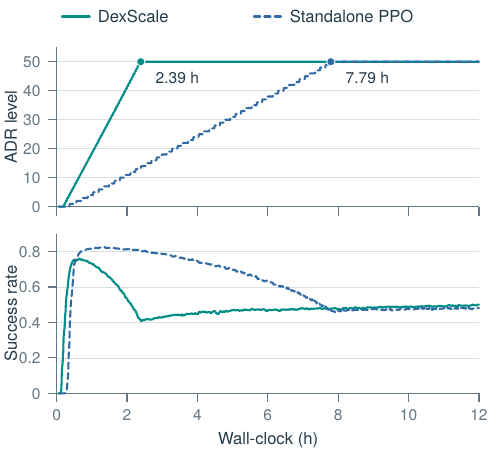}
\caption{\textbf{Disaggregated vs.\ synchronous training.} ADR level (top) and
training success (bottom) over wall-clock time for one run of each
recipe; labels mark when each run reached ADR~50.}
\label{fig:measured-operations}
\end{figure}

\textbf{How the overlap works.}
Using the buffer rules of Section~\ref{sec:experience-management}, the
learner trains on one batch while the generators keep filling free
slots as fast as they can. When the update finishes, fresh data is
already waiting.
Generators never pause for policy updates; they stop only when the
buffer is full or the flow-control rules call for it.

\textbf{Result.}
The \sys{} recipe reached ADR~50 in 2.47\,h on average over six runs,
versus 7.33\,h over four runs for the baseline
(Fig.~\ref{fig:measured-operations}): $2.97\times$ faster, while using a
third of the GPU-hours (9.9 versus 29.3). This shows the potential speedup from separating data generation and
learning. The same workflow carries over to other robots: the fourth column
of Fig.~\ref{fig:skills} shows a Rizon arm with a Sharpa hand trained
this way. Appendix~\ref{app:execution} lists the full training recipes.

\subsection{Elastic Co-Training}
\label{sec:elastic-evaluation}
\begin{figure*}[t]
\centering
\includegraphics[width=\textwidth]{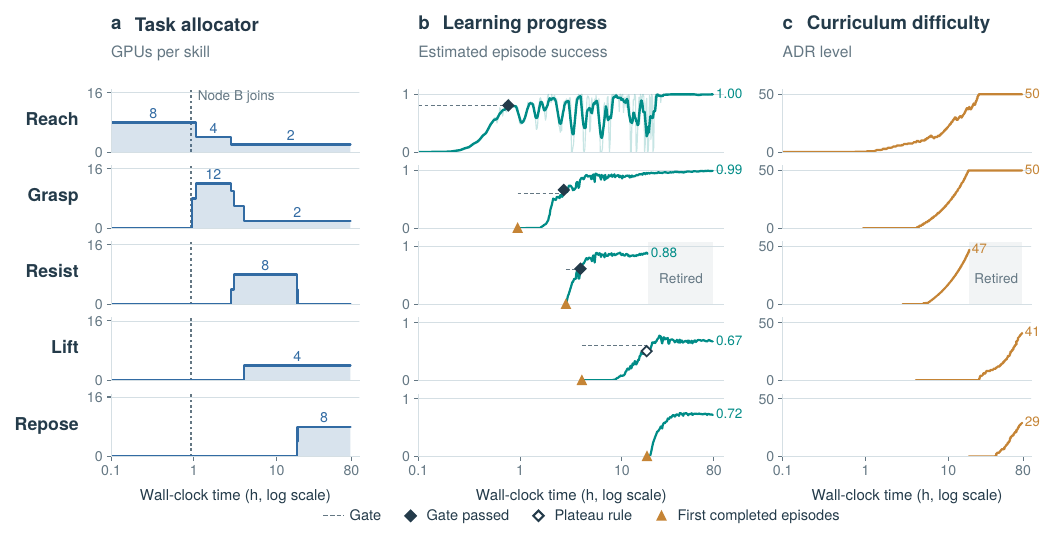}
\caption{\textbf{Elastic co-training: five skills, one policy, one growing job.}
A single \sys{} job trains one shared policy for 77.9\,h as it grows from
8 to 16 GPUs. (a)~GPUs assigned to each skill; the dotted line marks a
second node joining. (b)~Estimated episode success and each skill's
gate. (c)~ADR level.}
\label{fig:elastic-cotraining}
\end{figure*}

\textbf{Setup.}
This experiment puts elastic co-training to work, growing one training
job in both tasks and compute. A
single shared policy learns five manipulation skills in sequence:
reaching, grasping, holding a grasp against disturbances (resist),
lifting, and reposing (Fig.~\ref{fig:elastic-cotraining}). The job
starts with 8 GPUs on one node, all generating reaching data, and a
second node joins after about an hour, bringing it to 16 GPUs. Each
skill has its own ADR curriculum (Section~\ref{sec:disaggregated}) and a \emph{gate}: a success rate the skill must reach before the next
skill is added. When a skill passes its gate, or its success stops
improving (the plateau rule), the next skill is added. Adding a skill, moving generators
between skills, and retiring a skill are all live edits.

\textbf{Result.}
Over 77.9 hours, the policy took on all five skills without a single
restart. The GPUs followed the curriculum (panel~a): when grasping
arrived, it took 12 of the 16 GPUs and reaching dropped to 4, and as later skills arrived, reaching and grasping each kept a small allocation of 2 GPUs.
Keeping a few generators on earlier skills acts as \emph{rehearsal}, a
standard continual-learning safeguard: the policy keeps practicing
reaching and grasping while it learns new skills, and their success stays
near 100\% through the end of the run. Reaching and grasping climbed to the hardest ADR level, 50, with
success near 100\%. Resisting reached level 47 and 88\% success before
its eight GPUs were retired and handed to reposing. Lifting and reposing
were still climbing their curricula (levels 41 and 29) at 67\% and 72\%
success when the run ended. Reaching's success dips repeatedly while its
ADR level is rising, between 1 and 20 hours, and settles near 100\% once
its curriculum tops out. Appendix~\ref{app:execution} reports a second,
shorter trace on the Unitree H2 that also adds and removes learners.

\subsection{Single-Policy Co-Training Across Engines and Renderers}
\label{sec:cotraining}
\textbf{Why train on several engines and renderers.}
Domain randomization varies parameters such as friction and mass, but
every sample still uses the same engine's contact solver. PhysX and
Newton resolve contact differently~\citep{lei2025polysim}, so training
on both also varies the solver itself. The same
holds for images: randomizing lighting or textures keeps one renderer's
way of drawing a scene, while two renderers draw the same scene
differently. Co-training should therefore keep the policy from
overfitting to any one engine or renderer, which may also help it
generalize to the real world.

\textbf{Setup.}
We use Kuka--Allegro, adapted from the grasping task of
DextrAH-G~\citep{lum2024dextrahg}, and co-train in two settings. For
physics, we train three policies with the ADR curriculum of
Section~\ref{sec:disaggregated}: a PhysX-only policy, a Newton-only
policy, and a co-trained policy that learns from both engines. For
rendering, we train three vision policies in PhysX, each distilled from
a state-based teacher: an RTX-only policy, a Warp-only policy, and a
co-rendered policy that sees images from both Isaac Sim RTX and the
Newton Warp rasterizer. In both co-trained jobs, the two kinds of
generators run side by side on one node from the start, and the
learners send every update to all of them. The engine or renderer is a
per-generator setting; nothing else in the job changes.

\begin{figure}[!htbp]
\centering
\includegraphics[width=0.85\columnwidth]{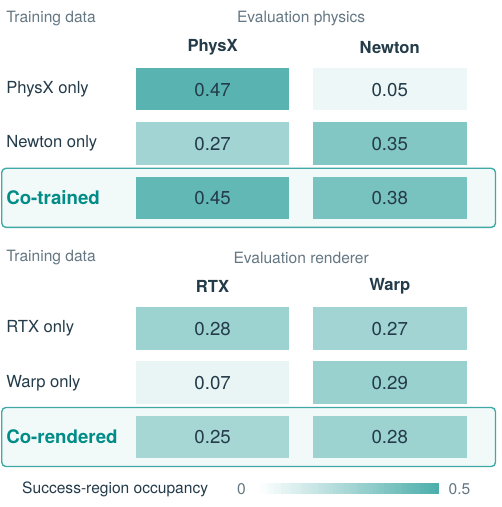}
\caption{\textbf{Training on one engine or renderer vs.\ both.} Success-region
occupancy (higher is better) of policies trained on one or both physics
engines (top) and of vision policies trained on one or both camera
renderers (bottom), each evaluated on both.}
\label{fig:engines}
\end{figure}

\textbf{Metric.}
We evaluate every policy on both engines or both renderers. Episodes
continue after the object first reaches the target, and we report
\emph{success-region occupancy}: the fraction of evaluation steps in
which the object lies within the task's target tolerance. This captures
both reaching the target and keeping the object there, independently of
the shaped reward.

\textbf{Result.}
A policy trained on only one engine or renderer can fail badly on the
other (Fig.~\ref{fig:engines}). The PhysX-only policy keeps the object
at the target 47\% of the time in PhysX, but only 5\% of the time in
Newton. Likewise, the Warp-only vision policy drops from 29\% on Warp to
7\% on RTX. Transfer in the other direction holds up better: the
Newton-only policy falls from 35\% to 27\% in PhysX, and the RTX-only
policy scores about the same on both renderers.

Co-training avoids these failures. The co-trained policy scores 45\% in
PhysX and 38\% in Newton, close to or above each single-engine policy on
its own engine. The co-rendered policy scores 25\% on RTX and 28\% on
Warp, within a few points of each single-renderer policy on its own
renderer. Transfer to physical hardware remains to be tested.

\subsection{Agentic Policy Discovery}
\label{sec:campaign}
Finally, we let an LLM agent use \sys{} the way a researcher would, over
many days. The tasks ranged from
backflips and stair climbing to rough-terrain walking and carrying a box
(Fig.~\ref{fig:campaign}; Appendix~\ref{app:campaign} lists all eight).
The researchers watched rollout videos and told the agent what they saw.
The agent watched training metrics and, through the control plane,
submitted revised configurations and continued training from the
policies it chose. Three episodes from the campaign show what this loop looks like in
practice.

\textbf{Detecting an unstable policy.}
In the balancing task, training reported success rates of 76--81\%.
During training, however, random exploration noise is added to every
action. When the agent evaluated the same policies without that noise,
success collapsed to 5--8\%, and the rollout videos showed unstable
behavior. The agent traced the problem to the amount of noise in the
policy's actions (the action standard deviation), which had grown far
too large. It capped this noise, tuned the related optimization
settings, abandoned the unstable runs, and launched new trials. A later checkpoint,
trained under different curriculum settings, reached 84--89\% success
without exploration noise (Appendix~\ref{app:campaign}).

\textbf{Revising a backflip curriculum.}
In the backflip task, the agent noticed that the policy collected the
landing reward without completing a rotation, and made that reward
conditional on a full rotation. Training also applied simulated forces
and torques to help the robot leave the ground and rotate, and withdrew
this assistance gradually. Each time the assistance was reduced, success
fell and the assistance had to be restored. After this happened
repeatedly, the agent slowed the withdrawal to give the policy more time
to adapt. A checkpoint from this run was then fine-tuned in two separate
directions: one for body pose alone, and one for pose together with
landing. This is multi-stage policy bootstrapping at work.

\textbf{Climbing stairs in stages.}
To teach the robot to climb stairs, the agent built the skill in three
stages: first rough ground with blocks and slopes but no stairs, then
terrain that was 40\% stairs with 5--15\,cm steps, and finally 50\%
stairs with steps up to 23\,cm. Each stage started from the policy
learned in the one before, so the robot never had to learn stair
climbing from scratch (Appendix~\ref{app:campaign}).

\section{Conclusion and Future Work}
Training a robot policy with RL is iterative, and progress is limited by
how long each cycle takes: launch, wait, inspect, change something, start
over. \sys{} replaces
that cycle with a training job that stays alive and can be steered:
researchers and LLM agents rewrite rewards, swap tasks, add data sources,
and resize compute while it runs, and every edit states what it keeps
and what it resets.

Our results show what this changes in practice. A reward edit takes
effect in under half a minute instead of several minutes. Separating
data generation from learning reached the hardest curriculum level
$2.97\times$ faster with a third of the GPU-hours. With elastic
co-training, one policy took on five skills as its job doubled in size,
without a restart. Policies co-trained on two engines or two renderers
performed well on both. And an LLM agent working with researchers drove
\sys{} for nine days, issuing over 1,000 launches to train specialist
policies for eight humanoid tasks.

When changing an experiment costs seconds rather than minutes, the
number of ideas an agent can test is limited only by compute, not by
restarts, and training becomes an ongoing collaboration between a
policy, the researchers who guide it, and the agents that carry out
their ideas.

The next step is to bring physical robots into the loop. Rollouts and
live demonstrations from hardware would flow into the same experience
buffer as simulated data, what the robot does in the real world would
shape the next revision, and the improved policy would return to the
robot for testing. Beyond that lies a bigger question: can a single control policy keep
learning indefinitely, acquiring new skills as its data and objectives
evolve, without forgetting the ones it already has? \sys{} provides the
infrastructure to start exploring it.

\clearpage
\bibliographystyle{plainnat}
\bibliography{refs,refs_agentic_v2}
\appendices

\section{What Each Edit Keeps and Resets}
\label{app:contract}
Section~\ref{sec:editing} introduced edit boundaries.
Table~\ref{tab:contract} lists, for each kind of edit, the state that
survives it and the state it changes or resets.

\begin{table}[!ht]
\centering\footnotesize
\caption{\textbf{What each edit keeps and resets.}}
\label{tab:contract}
\setlength{\tabcolsep}{3pt}
\begin{tabular}{@{}L{0.22\columnwidth}L{0.34\columnwidth}L{0.38\columnwidth}@{}}
\toprule
Edit & Kept & Changed or reset\\
\midrule
Reward edit, in place & Loaded simulation, learners, data in the
buffer & Reward used for newly collected data\\
\addlinespace
Generator added or removed & Other generators, learners, data already
in the buffer & The added or removed generator and its local state\\
\addlinespace
Training setting changed & Learner, loaded simulation, data in the
buffer & The changed numeric settings, applied between two updates\\
\addlinespace
Learner added or removed & Remaining learners and their memory, loaded
generators & Learner group, buffer capacity, and data held by removed
learners\\
\addlinespace
Reward script reloaded & Loaded simulation, checkpointed training
state & Task code, learner processes and their memory, data in the
buffer\\
\addlinespace
Learner replaced & Loaded generators and their environments,
checkpointed training state & Learner processes, policy and buffer
memory, data in the buffer\\
\bottomrule
\end{tabular}
\end{table}

\subsection{Who Owns the Buffer, and How Learners Read It}
Each learner owns the part of the experience buffer that sits in its
GPU's memory. Trajectories stored there survive when the generators that
wrote them leave the job, as long as that learner keeps running. A
learner can read a slot in one of two ways. It can read the slot in
place, holding a lease until the read finishes (the \texttt{zero\_copy}
setting of Section~\ref{sec:specification}), or it can copy the slot
into its own memory, which releases the lease as soon as the copy is
done. Copying frees slots sooner for the generators, at the cost of
extra GPU memory. When a learner reads a slot held on a different GPU,
the data travels over the link between the GPUs.

\subsection{How Generators Get the Policy}
By default (the \texttt{frozen} setting), the learner publishes a
complete, consistent copy of the policy weights and observation
statistics after each update, without pausing training. When the
learner is guaranteed not to be updating at the same time, generators
can instead read the learner's weights directly. For recurrent
policies, each edit also states whether hidden states are reset or
carried over.

\subsection{Reloads, Replacements, and Failures}
Two edits restart the learner from a checkpoint, and they differ in
what stays loaded. A reward script reload keeps the loaded physics
simulation but builds new task code and new training components on top
of it; individual environments and their episode histories are not
kept. A learner replacement keeps the generators' scripts and
environments running and connects them to new learners. Both restore
the policy weights, optimizer state, and normalization statistics from
a checkpoint and start with an empty buffer.

When learners are added or removed, the learners that stay keep their
part of the buffer. A joining learner copies the current training state
from one that stays, at a point between two updates, and a departing
learner's buffer data is discarded. A reward edit in place leaves the
simulation, the learners, and the buffer untouched; only newly collected
data uses the new reward. Filtering which stored data a learner may use
after an edit, and recomputing stored rewards, are left for future work.

If a generator fails, the others keep training going as long as they
supply enough data to satisfy the flow-control rules. If a learner
fails, the part of the buffer it held is lost with it: the control plane
starts a replacement with fresh memory, and all learners pause briefly
to recover together.

\FloatBarrier
\section{The DexRL Learning Library}
\label{app:dexrl}
DexRL is the learning library that supplies the policy networks and the
RL updates in our experiments. It runs on its own, on one GPU or on
several GPUs in one job, and inside \sys{}, where its learners read from
the shared experience buffer. The same algorithm code and configuration
files serve all three settings.

\textbf{Algorithms.}
DexRL implements PPO~\citep{schulman2017ppo} and SAPG~\citep{singla2024sapg},
a PPO variant designed for very large numbers of parallel environments,
for on-policy training; SAC~\citep{haarnoja2018sac} and
TD3~\citep{fujimoto2018td3} for off-policy training; and
DAgger~\citep{ross2011dagger} for distilling a policy from a teacher. We
use DAgger for the vision policies of Section~\ref{sec:cotraining}.

\textbf{Algorithm and buffer.}
An \texttt{Algorithm} holds the loss and update code. Before any memory
is allocated, it declares the named tensors it needs
(Section~\ref{sec:data-generators}) and its three buffer rules: sampling,
retention, and flow control (Section~\ref{sec:experience-management}).
It reads its data through the \texttt{Buffer} interface: whole rollouts
for on-policy methods such as PPO, or windows of steps drawn from stored
data for off-policy methods such as SAC. DexRL's own buffer, which lives
inside a single process, and \sys{}'s shared GPU buffer implement the
same interface, so the algorithm code does not change when it moves into
a \sys{} job. The rules are checked once, when the algorithm is attached
to its buffer; for example, an off-policy method cannot free its data
after a single use.

\textbf{Networks from configuration.}
Policies and critics are assembled by \texttt{BlockGraph} from a
configuration file that lists reusable blocks and how they connect:
observation encoders (MLPs, LSTMs, CNN and ResNet image encoders, and a
tactile encoder), a fusion block that combines several camera views, and
output heads, such as a Gaussian action head and a value head. The
critic can read privileged simulator state that the policy does not
observe. Moving from a state-based policy to a vision policy, or from PPO
to SAC, therefore changes the configuration, not the code.

\textbf{Environments.}
DexRL builds Isaac Lab environments and passes each data generator's
physics engine and camera renderer to Isaac Lab as task options. This is
how the generators of Section~\ref{sec:cotraining} select PhysX or
Newton, and RTX or Warp.

\textbf{Running inside \sys{}.}
When \sys{} starts a learner, it reads the environment's observation and
action spaces, builds the DexRL algorithm, and asks it for its tensor
list. \sys{} then allocates the shared buffer to match, attaches the
algorithm to it, and only then tells the data generators that the
learner is ready. Checkpoints hold the full learner state, including
network weights, optimizer and learning-rate schedule, and observation
normalizers, so a learner restarted from a checkpoint
(Section~\ref{sec:editing}) continues where the previous one stopped.

\FloatBarrier
\section{The Agentic Policy Discovery Campaign}
\label{app:campaign}
\subsection{Tasks and Launch Records}
The campaign covered eight whole-body and loco-manipulation tasks on the
Unitree H2: backflipping, stair climbing, rough-terrain walking,
flat-terrain walking, standing up, dynamic balancing, object reposing,
and walking while carrying a box.

The campaign log records 1,021 training launches. We counted each launch
once, removing duplicate log entries, and cross-checked the count
against the agent's experiment tracker. The launches used 17 task
configurations, which are finer-grained than the eight tasks above;
three launches could not be matched to a configuration. A launch counts
whether or not it produced a useful policy. The H2 policy library holds
74 checkpoints, five of which predate the campaign. The agent's notes,
the checkpoint metadata, and the configurations of each continued run
record which policy every run started from.

\subsection{Representative Agent Interventions}
\textbf{Backflip: reward and assistance.}
The agent made the landing reward depend on a completed rotation,
slowed the withdrawal of external assistance, and disabled drop-in
resets (assistance decay rate $0.002$). The resulting policy trained for
about 3,500 updates and then became the starting point for two
fine-tuning runs: one for body pose alone, and one for pose together
with landing.

\textbf{Stair climbing: a three-stage terrain curriculum.}
The agent trained through three terrain distributions in sequence,
starting each stage from the previous stage's policy:
\begin{enumerate}
\item \textbf{Stage 1:} rough ground, blocks, and slopes, with no stairs.
\item \textbf{Stage 2:} 40\% of the terrain covered by stairs, with
steps of 5--15\,cm.
\item \textbf{Stage 3:} 50\% of the terrain covered by stairs, with
steps up to 23\,cm.
\end{enumerate}

\textbf{Balancing: recovering from runaway exploration noise.}
During training, with exploration noise added to every action, balancing
policies succeeded 76--81\% of the time; evaluated without noise, they
succeeded only 5--8\% of the time. One checkpoint, at ADR level~5, had
action standard deviations between $3\times10^3$ and $6\times10^4$ per
action dimension, so its actions were dominated by noise. The agent
capped the action standard deviation and tuned the entropy bonus and
the penalties on actions that exceed their limits. A later checkpoint,
after about 730 updates at ADR level~3, reached 84--89\% success without
noise, measured over the final 150 steps across 64 environments. These
numbers come from different checkpoints and curriculum settings, so they
illustrate the diagnosis rather than measure the effect of the fix.

\subsection{Running on Several Nodes}
Campaign jobs ran on allocations of two or four pods. When processes had
to find each other at startup and could not do so across hosts, we
placed them on the same host. Relaunches that reused loaded simulations,
including restarts from checkpoints and restarts of the worker pool,
reached their first logged training metric in 35--60\,s, compared with
5--8 minutes for full restarts. These times come from the campaign logs
rather than from controlled measurements, and complement
Section~\ref{sec:latency} rather than replace it.

\FloatBarrier
\section{Experimental Details}
\label{app:execution}
\subsection{Control Dimensions of the Recorded Skills}
Table~\ref{tab:skill-control} lists the policy outputs and controlled joint
degrees of freedom (DoF) for the recorded skill demonstrations. The counts
exclude free-base pose, explicitly frozen joints, and decorative geometry.
These dimensions describe the visualized policies, rather than the separate
checkpoints used in the quantitative experiments.
\begin{table}[!ht]
\centering\footnotesize
\caption{\textbf{Control dimensions of the policies shown in the skill demonstrations.}}
\label{tab:skill-control}
\setlength{\tabcolsep}{4pt}
\begin{tabular}{@{}lrr@{}}
\toprule
Skill & \shortstack{Controlled\\joint DoF} & \shortstack{Policy\\outputs}\\
\midrule
Stand Up & 29 & 29\\
Backflip & 29 & 29\\
Box Carry & 73 & 73\\
Feet Box Lift & 29 & 29\\
Stair Climbing & 18 & 18\\
Rough-Terrain Walking & 18 & 18\\
H2 Flat-Terrain Walking & 18 & 18\\
G1 Flat-Terrain Walking & 18 & 18\\
Reach & 32 & 32\\
Grasp & 32 & 32\\
Lift & 32 & 32\\
Flower Pick-Up & 32 & 32\\
Repose & 30 & 32\\
Peg Insertion & 30 & 32\\
Rizon--Sharpa Lift & 29 & 29\\
\bottomrule
\end{tabular}
\par\smallskip
\begin{minipage}{\columnwidth}\footnotesize
Repose and Peg Insertion output 32 values, but waist roll and pitch are
overridden by fixed targets, leaving 30 controlled joint DoF.
Rizon--Sharpa Lift's 29 outputs encode 6 palm-pose coordinates, 22 finger
residuals, and 1 grasp-synergy coefficient. A geometric fabric maps these
commands to 7 arm and 22 hand joints; they are not 29 direct joint commands.
\end{minipage}
\end{table}

\subsection{Co-Training Across Physics Engines}
In the cross-engine experiment (Fig.~\ref{fig:engines}, top), PhysX and
Newton generators feed one policy from the start of training. Each cell
of the figure is one evaluation of one policy, over 2,000 steps across
512 environments. Policies are evaluated at ADR level~50 in PhysX and
level~40 in Newton; level numbers refer to each engine's own curriculum
and do not mean equal difficulty. We did not consistently record the
compute used by each run or whether each evaluation used sampled or
mean actions, so these numbers should not be read as deterministic
deployment performance.

A separate run on three nodes gives a second view. Judged by the rolling
median of the ADR level over 60 updates, the co-trained policy advanced
through Newton's curriculum earlier and further than the Newton-only
policy, while both the co-trained and the PhysX-only policies reached
ADR~50 in PhysX. These are different policies from those in
Fig.~\ref{fig:engines}, and the co-trained and single-engine runs used
different amounts of compute.

\subsection{Co-Training Across Renderers}
\label{app:renderers}
Each vision policy, or \emph{student}, is distilled from the same
state-based teacher on Kuka--Allegro, with PhysX physics and ADR fixed
at level~50. Each run uses one node with four L40S GPUs, each running
one data generator with 192 environments and one learner, and trains for
30,000 updates. In the co-rendered run, two generators use RTX and two
use Warp. We evaluate each student on both renderers without
exploration noise, over 512 episodes per cell. Table~\ref{tab:renderers}
reports success-region occupancy, as in the bottom of
Fig.~\ref{fig:engines}, together with a second run of each student from
a later code version and the teacher's score. We do not compare
per-episode success, because episodes last different lengths on the two
renderers.

\begin{table}[!ht]
\centering\footnotesize
\caption{\textbf{Cross-renderer evaluation of vision policies.}
Success-region occupancy; parentheses give a second run from a later
code version.}
\label{tab:renderers}
\setlength{\tabcolsep}{4pt}
\begin{tabular}{@{}L{0.42\columnwidth}L{0.24\columnwidth}L{0.24\columnwidth}@{}}
\toprule
Policy (training renderer) & Tested on RTX & Tested on Warp\\
\midrule
RTX-only student & 0.285 (0.249) & 0.267 (0.246)\\
Co-rendered student (2 RTX + 2 Warp) & 0.251 (0.211) & 0.281 (0.195)\\
Warp-only student & 0.070 (0.123) & 0.292 (0.248)\\
\midrule
State-based teacher (no cameras) & 0.651 & 0.618\\
\bottomrule
\end{tabular}
\end{table}

The same pattern appeared in the second run: the Warp-only student again
dropped on RTX, from 0.248 to 0.123. It also appeared in an earlier set
of runs with a different teacher and arm speed, measured by per-episode
success: the Warp-only student fell from 0.184 on Warp to 0.047 on RTX,
while the RTX-only (0.238 and 0.209) and co-rendered (0.279 and 0.262)
students did well on both. Students reach about 40\% of the teacher's
occupancy.

Warp renders a step 2.6$\times$ faster than RTX, which made the
Warp-only run 1.28$\times$ faster end to end on four GPUs. These runs
advance collection and learning in lockstep, so the co-rendered run
moves at the pace of its slowest generator and was the slowest of the
three.

\subsection{Disaggregated vs. Synchronous Training}
Table~\ref{tab:recipes} lists the two four-GPU recipes for
Kuka--Allegro. Over repeated runs, the \sys{} recipe reached ADR~50 in
$2.47\pm0.10$\,h (six runs, range 2.39--2.66\,h; 9.9 GPU-hours on
average), versus $7.33\pm0.41$\,h for the synchronous baseline (four
runs, range 6.81--7.79\,h; 29.3 GPU-hours): a $2.97\times$ wall-clock
speedup. We report the mean $\pm$ the sample standard deviation.

\begin{table}[!ht]
\centering\footnotesize
\caption{\textbf{The two four-GPU training recipes of
Section~\ref{sec:disaggregated}.}}
\label{tab:recipes}
\setlength{\tabcolsep}{3pt}
\begin{tabular}{@{}L{0.32\columnwidth}L{0.30\columnwidth}L{0.32\columnwidth}@{}}
\toprule
Setting & \sys{} (asynchronous) & Baseline (synchronous)\\
\midrule
GPUs & 3 generators + 1 learner & 4, each both collecting and learning\\
\addlinespace
Time to ADR~50 (mean $\pm$ SD) & $2.47\pm0.10$\,h ($n=6$) &
$7.33\pm0.41$\,h ($n=4$)\\
\addlinespace
GPU-hours (mean) & 9.9 & 29.3\\
\bottomrule
\end{tabular}
\end{table}

\subsection{Live Task and Resource Changes}
\begin{figure}[!ht]
\centering
\includegraphics[width=\columnwidth]{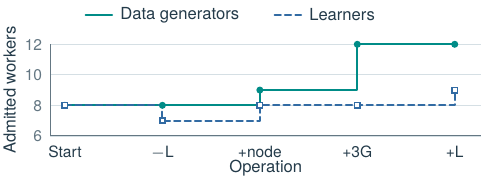}
\caption{\textbf{Live changes to a running H2 job.} Data generators and
learners in the job after each change: start, remove a learner ($-$L),
add a node (+node), add three generators (+3G), and add a learner (+L).
Counts include generators that are still starting up.}
\label{fig:elastic-resources}
\end{figure}

This second elastic experiment runs on the Unitree H2 and starts with a
reaching task, PalmReach, on one node. The trace in
Fig.~\ref{fig:elastic-resources} records the changes made to the running
job: removing a learner on the first node while its
generator kept collecting; adding a second node with a new TablePush
generator and learner; adding three generators and a second learner on
that node; and switching a generator on the first node from PalmReach to
TablePush. Generator counts include generators whose environments were
still starting up. The job never restarted, simulation workers that a
change did not affect stayed loaded, and after each change training
continued with the new configuration.

\subsection{Reward-Edit Turnaround}
Table~\ref{tab:turnaround} breaks down the measurements behind
Section~\ref{sec:latency}. As in the main text, cluster times exclude
waiting for nodes to be assigned and started. The single-node runs use
4,096 environments: the standalone baseline runs on one GPU, while
\sys{} uses separate GPUs for the generator and the learner. The cluster
runs use 16,384 environments on four GPUs, which \sys{} shares between
four generators and four learners.

The table compares four ways to apply a reward change:
\begin{itemize}
\item \textbf{Full restart (baseline):} stop the job and launch a new
one from scratch.
\item \textbf{Worker-pool restart:} restart the simulation workers
themselves. This is timed from the restart command, which is why it can
take longer than the baseline.
\item \textbf{Reused workers, new simulation:} keep the worker processes
running but build a fresh simulation.
\item \textbf{\sys{}, simulation kept loaded:} stop the job and start a
new one on the same workers, reusing the loaded simulation and reloading
only the reward code.
\end{itemize}

The last path still starts a new learner with an empty buffer, so its
time reflects only the savings from keeping the simulation loaded.
\sys{} can go further: it can keep the running learner and its buffer
and replace only the data generators with ones that use the new reward
(Table~\ref{tab:contract}). This skips starting a new learner and
refilling its buffer, so the edit takes effect even sooner. Each path
was timed once during development, and software setup and coordination
between workers were not timed separately. The bottom of the table times
simulation setup alone, from scratch versus reusing a loaded simulation;
it covers a narrower span than the end-to-end times above.

\begin{table}[!ht]
\centering\footnotesize
\caption{\textbf{Time to apply a reward edit, and simulation setup time.}}
\label{tab:turnaround}
\setlength{\tabcolsep}{3pt}
\begin{tabular}{@{}L{0.40\columnwidth}L{0.26\columnwidth}L{0.28\columnwidth}@{}}
\toprule
How the edit is applied & Single node (4,096 envs) & Cluster (16,384 envs, 4 GPUs)\\
\midrule
Full restart (baseline) & 160\,s & 423\,s\\
\addlinespace
Worker-pool restart & 183\,s & 341\,s\\
\addlinespace
Reused workers, new simulation & 157\,s & 239\,s\\
\addlinespace
\sys{}, simulation kept loaded & 24\,s & 28\,s\\
\midrule
Simulation setup only & \multicolumn{2}{c@{}}{From scratch $\rightarrow$ reused}\\
\midrule
PhysX & \multicolumn{2}{c@{}}{$138.4\,\mathrm{s}\rightarrow3.8\,\mathrm{s}$}\\
Newton & \multicolumn{2}{c@{}}{$21.7\,\mathrm{s}\rightarrow1.4\,\mathrm{s}$}\\
\bottomrule
\end{tabular}
\end{table}

\end{document}